\documentclass[sigconf,nonacm]{acmart}

\usepackage{bm}
\usepackage{multirow}
\usepackage{enumitem}
\usepackage[capitalise]{cleveref}
\usepackage{makecell}
\usepackage{tikz}
\usepackage{pgfplots}
\pgfplotsset{compat=1.18}
\usetikzlibrary{arrows.meta}
\definecolor{hrBlue}{HTML}{2364A0}
\definecolor{hrPurple}{HTML}{8064A2}
\definecolor{hrTeal}{HTML}{16887C}
\definecolor{hrOrange}{HTML}{BB752D}
\definecolor{hrGray}{HTML}{8593A3}
\pgfplotsset{hrAxis/.style={font=\sffamily\footnotesize,
  tick label style={font=\sffamily\footnotesize},
  label style={font=\sffamily\footnotesize},
  axis line style={black!35},tick style={black!35},
  grid style={black!10},axis x line*=bottom,axis y line*=left,
  legend style={draw=none,font=\sffamily\footnotesize,cells={anchor=west}},
  scaled ticks=false}}

\usepackage{tikz}
\usepackage{pgf-pie}
\usepackage{pgfplots}
\pgfplotsset{compat=1.18}
\usepgfplotslibrary{groupplots}
\usepackage{xcolor}

\definecolor{proprag}{HTML}{1b9e77}
\definecolor{linearrag}{HTML}{d95f02}
\definecolor{hipporag2}{HTML}{7570b3}
\definecolor{psirag1}{HTML}{e7298a}
\definecolor{dpr}{HTML}{66a61e}
\definecolor{dprbm25}{HTML}{e6ab02}
\definecolor{psiragtree}{HTML}{a6761d}

\pgfplotscreateplotcyclelist{mycolors}{
    {fill=proprag, draw=black},
    {fill=linearrag, draw=black},
    {fill=hipporag2, draw=black},
    {fill=psirag1, draw=black},
    {fill=dpr, draw=black},
    {fill=dprbm25, draw=black},
    {fill=psiragtree, draw=black}
}

\begin{document}

\title{HighwayRAG: Compiling Entity-Mediated Walks into a Passage Graph for Millisecond Multi-Hop 
Retrieval}

\author{%
\setlength{\tabcolsep}{12pt}
\begin{tabular}{@{}cccc@{}}
Shuning Tang & Wei Peng & Xu Liu & Tingsong Jiang \\[3pt]
Yang Yang & Benrong Zhang & Peng Wu & Wen Yao$^{*}$
\end{tabular}%
}
\renewcommand{\authors}{Shuning Tang, Wei Peng, Xu Liu, Tingsong Jiang, Yang Yang, Benrong Zhang, Peng Wu, Wen Yao}

\affiliation{
    \institution{\vspace{4pt}
    Intelligent Game and Decision Laboratory}
    \country{China}
    \institution{
    \href{mailto:tsn12345@163.com}{\texttt{tsn12345@163.com}},
    $^{*}$\href{mailto:wendy0782@126.com}{\texttt{wendy0782@126.com}}}
}

\renewcommand{\shortauthors}{Tang et al.}

\begin{abstract}
Multi-hop question answering (QA) requires large language
models to combine evidence from multiple passages.
Graph-based retrieval-augmented generation (GraphRAG)
links passages through entities and retrieves evidence
using graph algorithms such as Personalized PageRank (PPR).
However, iterative PPR repeatedly updates passage and
entity scores, increasing online retrieval cost.
To identify which evidence benefits most from graph
propagation, we compare coverage across retrieval methods:
graph propagation provides greater gains for evidence
whose retrieval depends on intermediate answers, while
dense retrieval already covers most evidence for initial
reasoning steps at low cost.
These complementary strengths motivate dense passage
seeding followed by efficient passage-to-passage propagation.
We therefore propose HighwayRAG, which compiles
entity-mediated PPR walks offline into weighted passage
highways.
Each highway aggregates multi-step walk contributions,
allowing a small, fixed number of online passage-level
propagation steps without updating intermediate entities.
Finally, candidates from graph propagation, dense retrieval,
and lexical retrieval are fused for complementary
evidence coverage.
Controlled experiments on MuSiQue show a 13.3-fold
propagation-module speedup over original-graph PPR
with nearly unchanged coverage.
Across three multi-hop QA benchmarks, HighwayRAG achieves
leading retrieval and answer quality while accelerating
retrieval.
This efficiency advantage persists on a larger corpus
pooling passages from all three benchmarks, with over
$550\times$ faster retrieval than LinearRAG, the fastest
competing graph-based baseline.

\end{abstract}



\maketitle

\section{Introduction}
Retrieval-augmented generation (RAG) enables large language
models (LLMs) to answer knowledge-intensive questions using
external evidence~\cite{lewis2020retrieval,procko2024graph}.
In multi-hop question answering, this evidence is distributed
across passages, and locating one supporting passage may
require information obtained from another~\cite{
yang2018hotpotqa,ho2020constructing,trivedi2022musique}.
Common RAG systems retrieve passages through dense or
lexical query--passage matching, as exemplified by dense passage retrieval (DPR)~\cite{karpukhin2020dense} and
BM25~\cite{robertson1995okapi}.
Such matching struggles to identify supporting passages
whose relevance depends on intermediate facts absent from
the query.
Graph-based RAG (GraphRAG) addresses this difficulty by
linking passages through entities, allowing retrieval to
expand from initially retrieved evidence to additional
supporting passages~\cite{peng2024graphragsurvey}.

To perform this expansion, several graph-based retrievers
use Personalized PageRank
(PPR)~\cite{Page1999ThePC,Jeh2003ScalingPW,10.1145/511446.511513}
to combine query-specific relevance with connections
between passages and entities~\cite{hipporag2,prorag,linearrag}.
Its iterative computation updates passage and entity
scores over successive rounds to obtain a passage ranking.
However, repeating these updates for each query introduces
substantial online retrieval overhead.
This motivates us to investigate how to preserve the
evidence expansion enabled by entity connections in
GraphRAG while reducing online retrieval latency,
with potential benefits for latency-sensitive
Web question answering.

\begin{figure}[t]
    \centering
    \includegraphics[width=0.95\columnwidth]{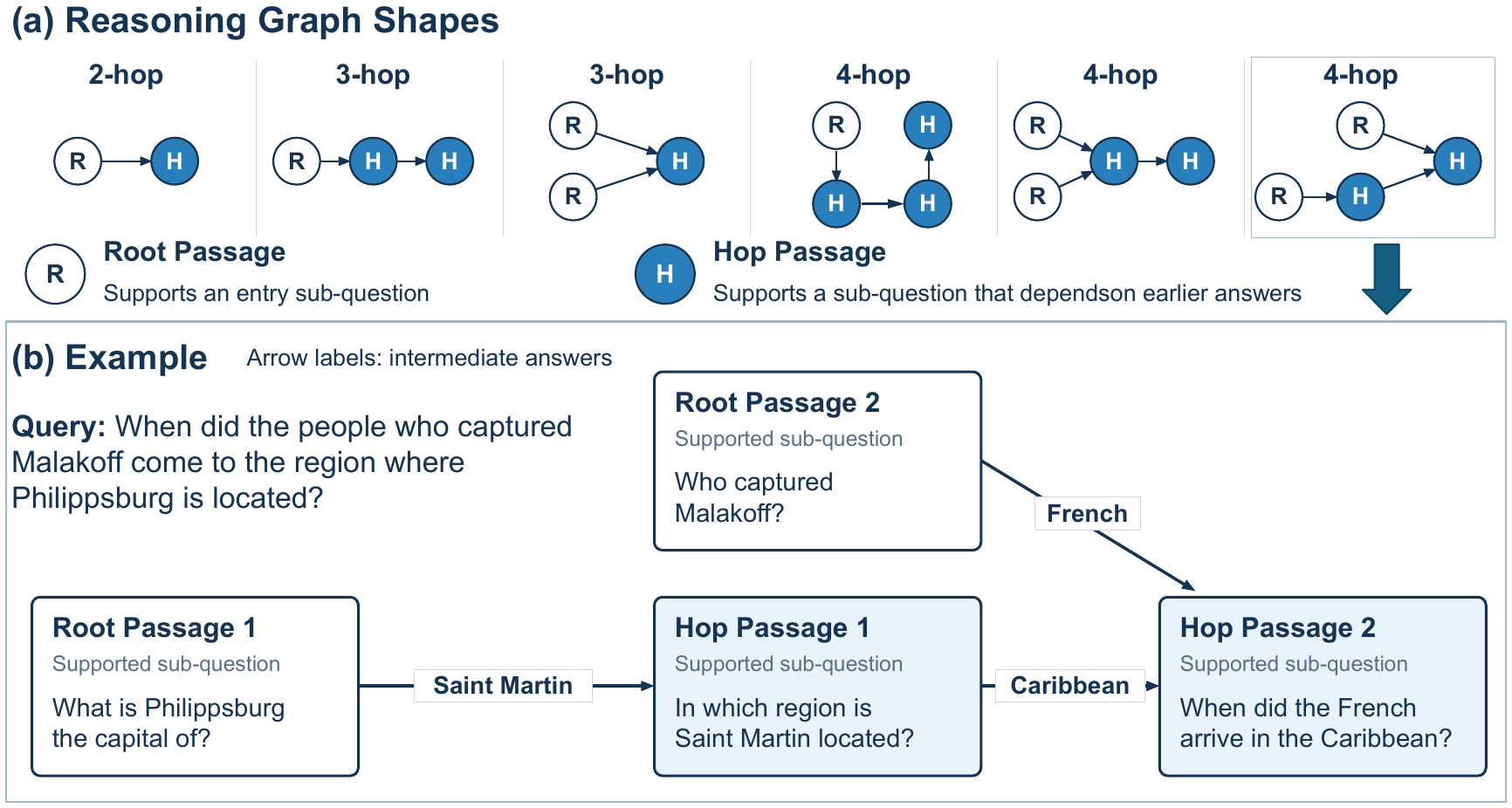}
    \caption{Reasoning graph shapes and an example from MuSiQue. Root passages support entry sub-questions, whereas hop passages support sub-questions that depend on earlier answers. Arrows indicate reasoning dependencies; labels in the example show the intermediate answers.}
    \label{fig:Intro1}
\end{figure}

To identify where the additional computation of graph
propagation is most useful, we conduct a preliminary
study on MuSiQue~\cite{trivedi2022musique}, comparing
supporting-passage coverage across retrieval methods.
Using the annotated reasoning dependencies illustrated
in Figure~\ref{fig:Intro1}, we distinguish root passages,
which support sub-questions that do not require earlier
answers, from hop passages, which support sub-questions
that depend on those answers.
The results show that graph-based retrieval provides
greater additional coverage of hop passages, whereas
DPR, optionally combined with BM25, already covers much
of the root evidence.

This contrast motivates a division of retrieval work:
use inexpensive dense and lexical retrieval to obtain
initial candidates, then apply graph propagation to
extend their evidence coverage.
In particular, DPR already supplies relevant passages
that can serve directly as propagation seeds, avoiding
the need to establish an entity-seeded entry point
for this expansion.
However, passage seeding alone does not remove the cost
of propagating through intermediate entities.
Reducing this cost requires changing how the propagation
is computed, not merely where it starts.
For PPR on a fixed corpus graph, query-specific relevance
is encoded in the restart vector, whereas the propagation
operator is query-independent.
This separation suggests precomputing entity-mediated
walk contributions, so that online retrieval can expand
passage seeds with less propagation work and lower latency.

To realize this design, we propose HighwayRAG, which
compiles entity-mediated walks in a passage--entity graph
into a passage graph during offline indexing.
Specifically, we eliminate entity variables from
passage-seeded PPR to express propagation directly
between passages.
A truncated Neumann expansion and sparsification then
produce weighted passage highways, each aggregating
multi-step entity-walk contributions.
The resulting passage graph moves the computation of
these contributions offline, reducing the work required
for online retrieval.

\begin{figure}[t]
    \centering
    \includegraphics[width=0.95\columnwidth]{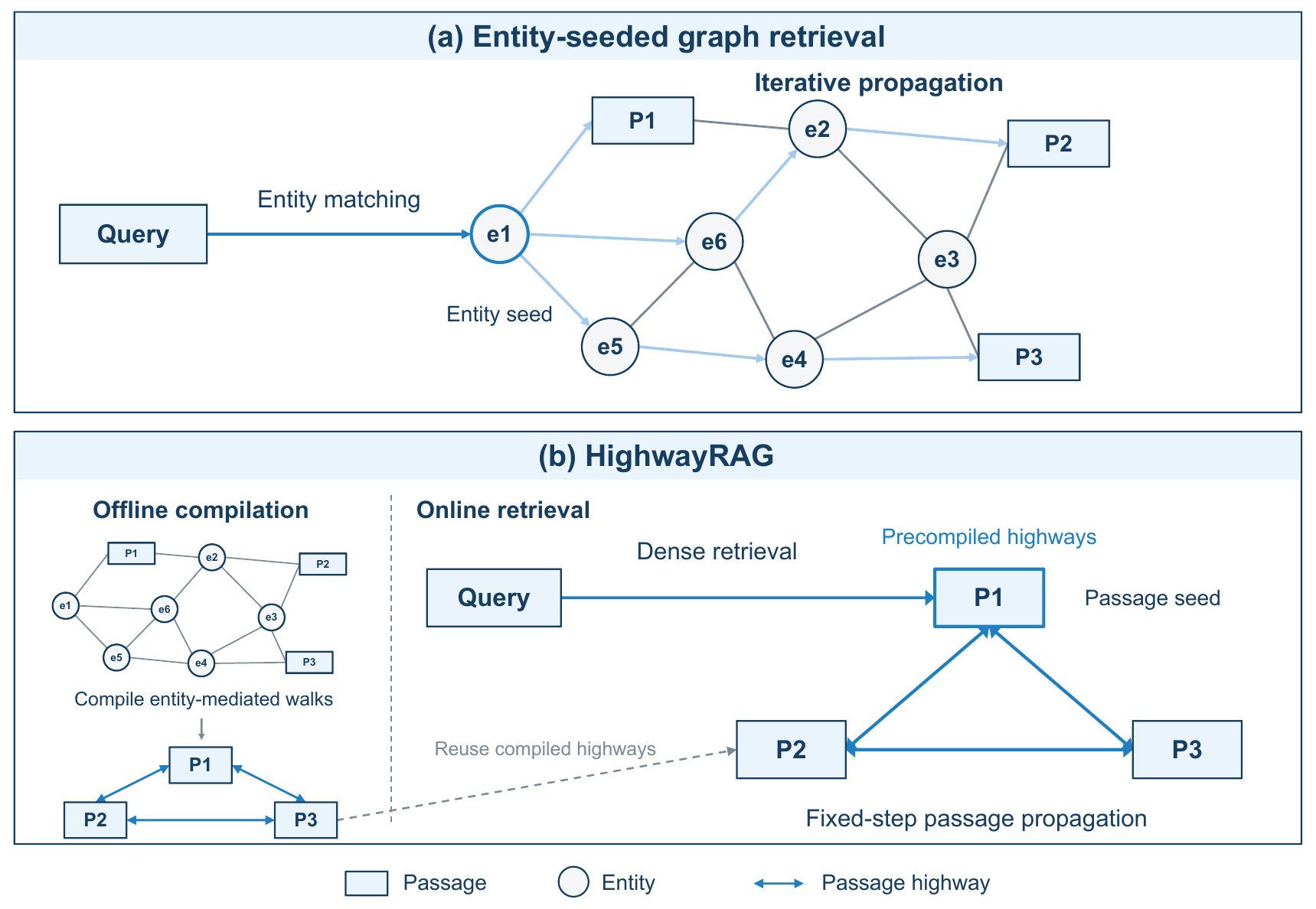}
    \caption{Entity-seeded graph retrieval versus HighwayRAG.
(a) Retrieval starts from entity seeds and propagates
through the passage--entity graph.
(b) HighwayRAG compiles entity-mediated walks into
passage highways offline, then uses densely retrieved
passages as seeds for fixed-step online propagation
on the compiled passage graph.}
    \label{fig:Intro2}
\end{figure}

During online retrieval, HighwayRAG starts from passages
retrieved by DPR and performs a small, fixed number of
propagation steps on the compiled passage graph to
retrieve additional evidence, as illustrated in
Figure~\ref{fig:Intro2}.
Because highway weights already aggregate multi-step
entity-mediated walk contributions, each passage-level
step applies these contributions without updating
intermediate entity scores.
This combines inexpensive passage seeding with low-cost
graph propagation, reducing online retrieval latency.
Finally, candidates from highway propagation, DPR, and
BM25 are fused by source count to produce the final
passage ranking, exploiting their complementary coverage
of root and hop passages.
Optional entity-level retrieval paths supply additional
candidates to this fusion to broaden evidence coverage. 
Our contributions are threefold:
\begin{enumerate}[nosep]
    \item We identify complementary root/hop coverage across
retrievers with markedly different online costs: inexpensive dense retrieval
already covers much of the root evidence, whereas
graph propagation provides greater additional hop
coverage at substantially higher retrieval cost.
This motivates combining dense passage seeding with
passage-to-passage graph propagation to reduce the
online computation spent propagating through
intermediate entities.

\item Building on this observation, we propose HighwayRAG,
which compiles entity-mediated PPR walks offline into
highways connecting passage nodes. On the resulting
passage graph, each propagation step directly applies
precomputed multi-step walk contributions, avoiding
intermediate entity updates. This enables low-cost
retrieval from dense passage seeds with a small, fixed
number of online propagation steps.
\item Experiments on three multi-hop QA benchmarks and their
combined corpus demonstrate that HighwayRAG substantially
accelerates retrieval while achieving leading retrieval
and answer quality.
Controlled experiments further show that highway
compilation reduces online retrieval time while
retaining coverage close to original-graph PPR.
\end{enumerate}

\begin{figure*}[t]
\centering
\begingroup
\definecolor{FThreeBlue}{HTML}{2868A5}
\definecolor{FThreeGray}{HTML}{697586}
\definecolor{FThreePurple}{HTML}{8873A8}
\definecolor{FThreeGrid}{HTML}{E5EAF0}
\definecolor{FThreeInk}{HTML}{263746}
\begin{tikzpicture}[
  x=1cm,
  y=1cm,
  font=\fontsize{9}{11}\selectfont,
  every node/.style={text=FThreeInk,inner sep=1pt}
]
\path[use as bounding box] (0,-.18) rectangle (17.65,4.85);

\fill[FThreeGray] (3.15,4.62) circle (2.5pt);
\node[anchor=west] at (3.31,4.62) {Dense / lexical};
\fill[FThreeBlue] (7.18,4.55) rectangle (7.32,4.69);
\node[anchor=west] at (7.43,4.62) {Graph-based};
\fill[FThreePurple]
  (11.46,4.70)--(11.38,4.55)--(11.54,4.55)--cycle;
\node[anchor=west] at (11.66,4.62) {Tree-based};

\foreach \name/\yy in {
  DPR/3.6,
  DPR+BM25/3.1,
  PropRAG/2.6,
  LinearRAG/2.1,
  HippoRAG2/1.6,
  PsiRAG (Agentic)/1.1,
  PsiRAG (Tree)/0.6
}{
  \node[anchor=west] at (0,\yy) {\name};
}

\foreach \xx/\ttl in {
  3.0/{(a) Recall@20},
  7.8/{(b) Root@20},
  12.6/{(c) Hop@20}
}{
  \begin{scope}[shift={(\xx,0)}]
    \node[font=\fontsize{10}{12}\selectfont\bfseries]
      at (1.9,4.12) {\ttl};
    \foreach \tick in {40,60,80,100}{
      \pgfmathsetmacro{\tx}{(\tick-35)/65*3.7}
      \draw[FThreeGrid,line width=.45pt] (\tx,.35)--(\tx,3.85);
      \node[anchor=north,font=\fontsize{8}{10}\selectfont]
        at (\tx,.27) {\tick};
    }
    \draw[FThreeGrid,line width=.5pt] (0,.35)--(3.7,.35);
    \draw[FThreeGrid,dashed] (0,2.85)--(4.2,2.85);
    \draw[FThreeGrid,dashed] (0,1.35)--(4.2,1.35);
    \node[anchor=north,font=\fontsize{8}{10}\selectfont]
      at (1.9,-.01) {(\%)};
  \end{scope}
}

\foreach \xx/\yy/\value/\family in {
  3.0/3.6/68.7/0,3.0/3.1/68.68/0,3.0/2.6/77.8/1,
  3.0/2.1/74.1/1,3.0/1.6/74.0/1,3.0/1.1/72.67/2,
  3.0/0.6/58.9/2,
  7.8/3.6/91.70/0,7.8/3.1/94.10/0,7.8/2.6/94.65/1,
  7.8/2.1/95.30/1,7.8/1.6/92.95/1,7.8/1.1/87.15/2,
  7.8/0.6/82.80/2,
  12.6/3.6/50.72/0,12.6/3.1/48.43/0,12.6/2.6/65.50/1,
  12.6/2.1/57.92/1,12.6/1.6/59.52/1,12.6/1.1/61.95/2,
  12.6/0.6/39.68/2
}{
  \pgfmathsetmacro{\px}{\xx+(\value-35)/65*3.7}
  \ifnum\family=0
    \fill[FThreeGray] (\px,\yy) circle (2.5pt);
  \else\ifnum\family=1
    \fill[FThreeBlue]
      (\px-.07,\yy-.07) rectangle (\px+.07,\yy+.07);
  \else
    \fill[FThreePurple]
      (\px,\yy+.09)--(\px-.08,\yy-.06)--(\px+.08,\yy-.06)--cycle;
  \fi\fi
  \node[anchor=west,font=\fontsize{8}{10}\selectfont]
    at (\px+.11,\yy)
    {\pgfmathprintnumber[fixed,fixed zerofill,precision=1]{\value}};
}
\end{tikzpicture}
\endgroup
\caption{Retrieval coverage on MuSiQue, decomposed into Recall@20,
Root@20, and Hop@20. DPR and DPR+BM25 already cover most root
passages, while the evaluated graph-based retrievers provide greater
hop-passage coverage. DPR uses Jina-v3 embeddings; all panels share
the same scale.}
\label{fig:three_metrics}
\end{figure*}
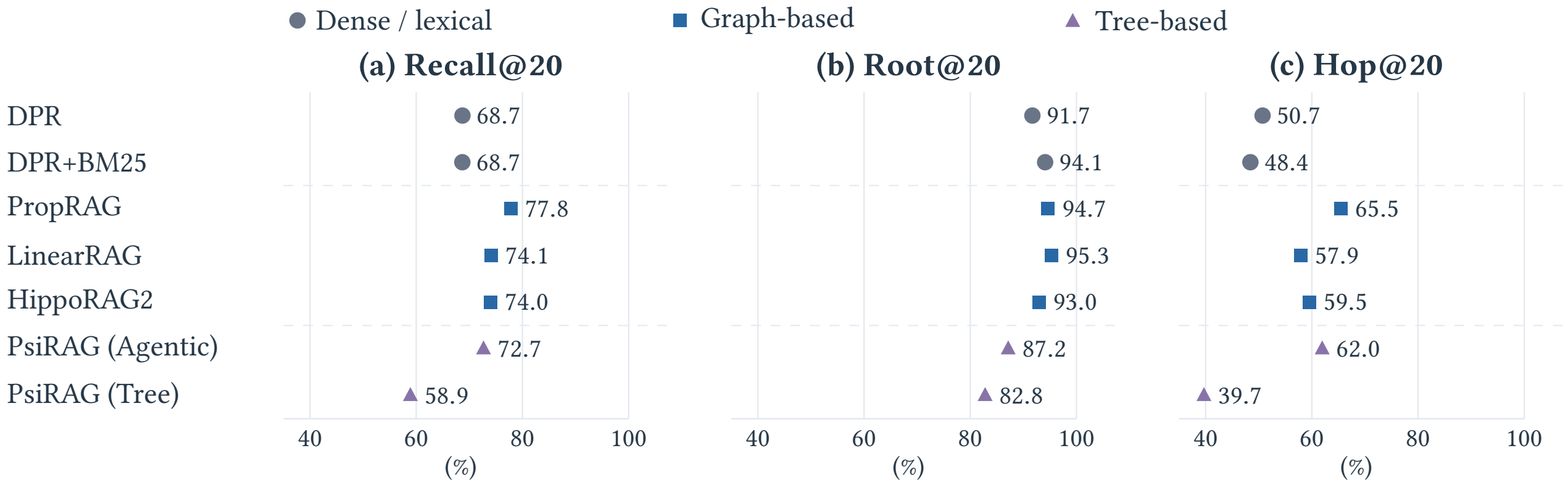

\section{Related Work}
\label{sec:related}
\subsection{Multi-hop QA and Evidence Retrieval}

Multi-hop QA requires combining evidence from multiple
passages, and finding subsequent evidence often depends
on answers obtained in earlier
steps~\cite{yang2018hotpotqa,ho2020constructing,
trivedi2022musique}.
Self-Ask~\cite{press2022selfask} generates follow-up
questions that can be answered using a search engine.
IRCoT~\cite{trivedi2023ircot} interleaves retrieval with
reasoning steps, while Iter-RetGen~\cite{iterretgen}
uses generated responses to guide subsequent retrieval.
Complementary approaches adapt retrieval during generation:
FLARE~\cite{jiang2023flare} triggers retrieval when a
predicted sentence contains low-confidence tokens,
while Self-RAG~\cite{selfrag} learns to retrieve on demand.
These approaches couple evidence retrieval with online
generation.
To improve efficiency, CompactRAG~\cite{yang2026compactrag}
reduces repeated LLM calls through offline atomic QA
construction, while PruneRAG~\cite{jiao2026prunerag}
uses confidence-guided query decomposition and pruning
to limit redundant retrieval and reasoning.
HighwayRAG instead reduces graph propagation cost
through offline compilation, motivated by the complementary
root/hop coverage of direct retrieval and graph expansion.

\subsection{Index Construction for Structure-Augmented RAG}

Structure-augmented RAG supports multi-hop retrieval
by connecting evidence distributed across passages.
Existing studies organize these connections through
entity or proposition graphs~\cite{hipporag2,prorag},
hierarchical representations~\cite{raptor,psirag,bookrag2025},
or hypergraphs~\cite{hypergraphrag2025,hgrag2025}.
To reduce graph construction cost,
LinearRAG~\cite{linearrag} and EHRAG~\cite{ehrag2026}
use lightweight entity extraction.
However, reducing index construction cost does not
itself remove repeated entity updates during online
propagation.
To reduce these online updates, HighwayRAG compiles
entity-mediated PPR walks into passage-to-passage
edges during indexing, allowing online passage
propagation to use the precomputed walk contributions
directly.

\subsection{Retrieval in Structure-Augmented RAG}
Structure-augmented retrieval supports multi-hop QA by following
connections to evidence that is difficult to retrieve
from the query alone.
LinearRAG~\cite{linearrag} activates relevant entities
before applying PPR for passage ranking, while
HippoRAG2~\cite{hipporag2} initializes both passage
and phrase nodes for PPR.
PropRAG~\cite{prorag} combines PPR-based subgraph
selection with proposition-path beam search and
path-informed PPR ranking,
and DA-RAG~\cite{zeng2026darag}
uses chunk-level retrieval to guide community search
over entity subgraphs.
Learned and agent-based methods~\cite{gfmrag2025,
greasoner2026,hyperrag2026,graphragr12025,graphr12025}
learn retrieval policies or use multi-step reasoning
to guide evidence selection.
These methods differ in how they initialize and
traverse their indexes.
HighwayRAG reduces online propagation work by changing
how propagation is computed: each step on its compiled
passage graph uses precomputed multi-step entity-walk
contributions without updating intermediate entities.
It therefore retrieves evidence from densely retrieved
passage seeds using a small, fixed number of
propagation steps.

\section{Preliminary Study}
\label{sec:preliminary}

\subsection{The Root/Hop Decomposition}
\label{sec:root-hop}

We compare retrieval coverage on MuSiQue by grouping
supporting passages according to the annotated reasoning
dependencies illustrated in Figure~\ref{fig:Intro1}.

\begin{definition}[Root and Hop Passages]
\label{def:root_hop}

MuSiQue constructs multi-hop questions from single-hop
sub-questions, each associated with a supporting passage
and an answer~\cite{trivedi2022musique}.
For a question $q$, a \emph{root passage} supports an
entry sub-question that does not depend on another
sub-question's answer.
A \emph{hop passage} supports a sub-question that depends
on answers to preceding sub-questions.
We denote the corresponding passage sets by
$\mathrm{Root}(q)$ and $\mathrm{Hop}(q)$.
\end{definition}

\subsection{Retrieval Coverage and Design Motivation}

Figure~\ref{fig:three_metrics} compares supporting-passage
coverage across retrieval methods on MuSiQue.
For hop passages, HippoRAG2, PropRAG, and LinearRAG
achieve 57.92--65.50\% Hop@20, compared with 50.72\%
for DPR and 48.43\% for DPR+BM25.
In contrast, DPR already achieves 91.70\% Root@20,
increasing to 94.10\% when combined with BM25,
close to the 92.95--95.30\% range of these graph-based
retrievers.
Thus, the additional coverage from graph-based retrieval
is more pronounced for hop evidence that depends on
earlier answers.

This contrast motivates using inexpensive dense retrieval
to obtain passage seeds, then applying graph propagation
to retrieve additional hop evidence.
However, starting from passages does not remove the
intermediate entity updates required by the original
passage--entity graph.
Reducing this cost therefore requires changing the
propagation computation, not merely its starting nodes.
This motivates compiling entity-mediated walks into
passage-to-passage connections offline, so online retrieval
can propagate directly between passages at lower cost.

\begin{figure*}[t]
  \centering
  \includegraphics[width=0.95\textwidth]{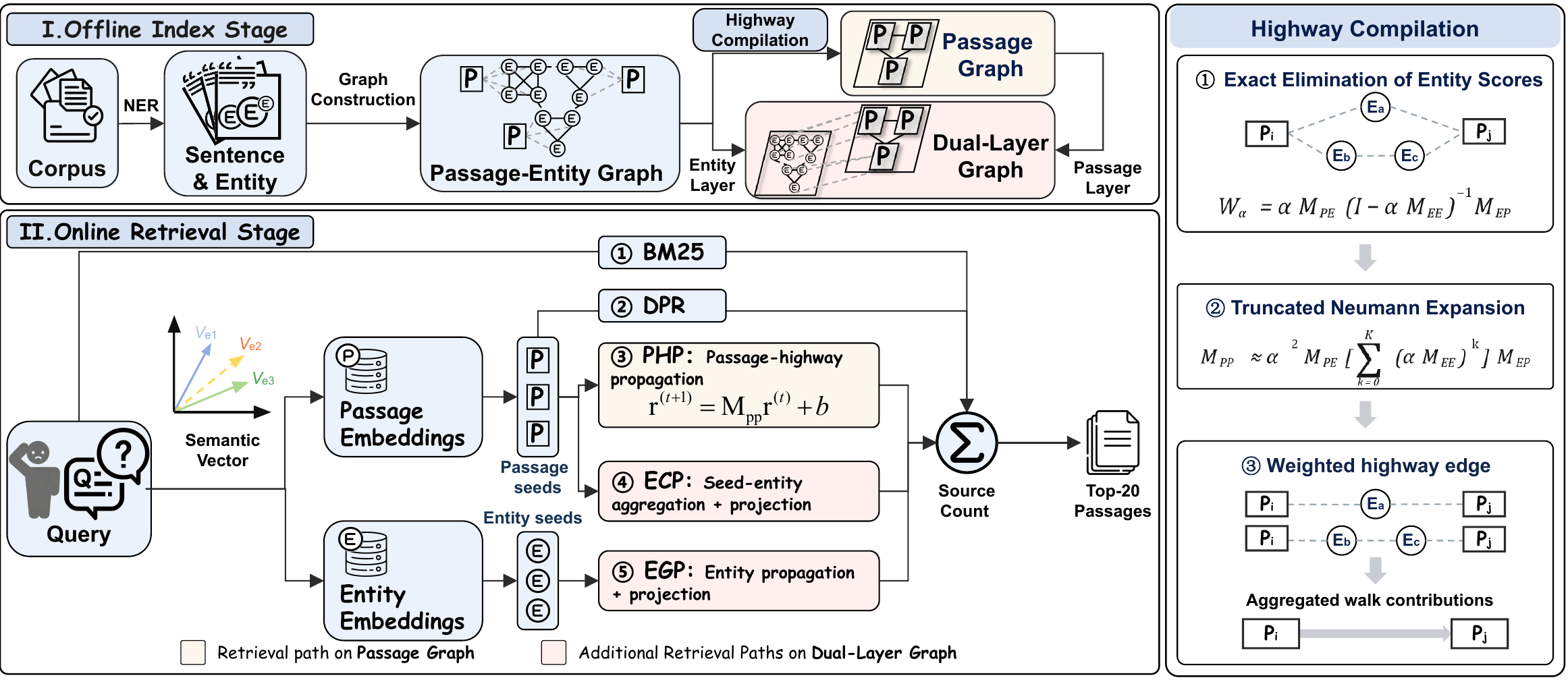}
  \caption{Overview of HighwayRAG.
Offline, eliminating entity scores from the PPR equations
and applying a truncated Neumann expansion produce
weighted passage highways.
Online, PHP retrieves additional passages from DPR seeds
over the compiled graph, and source-count fusion combines
its candidates with DPR and BM25 results.
DG additionally enables ECP and EGP over the retained
entity layer.}
  \label{fig_framework_overview}
\end{figure*}

\section{Methodology}

To implement this design, HighwayRAG separates offline
passage-graph compilation from online retrieval
(Figure~\ref{fig_framework_overview}).
Offline, it compiles entity-mediated PPR walks into
weighted passage connections.
Online, it uses DPR passages as seeds for a small,
fixed number of propagation steps on the compiled graph,
then fuses the resulting candidates with complementary
retrieval sources.

\subsection{Offline Index Stage}
\subsubsection{Passage--Entity Graph Construction}

We construct the input passage--entity graph using
lightweight named entity recognition (NER) and noun-chunk
extraction from each sentence, without LLM-based extraction.
Entities with identical surface forms are merged
across passages.

The graph contains three edge families.
Passage--entity edges $E_{PE}$ link passages to their
entities, assigning higher weights to named entities
than noun chunks.
Co-occurrence edges $E_{\mathrm{co}}$ link entities
within the same sentence and accumulate their
co-occurrence weights.
Similarity edges $E_{\mathrm{sim}}$ link embedding-based
nearest neighbors whose cosine similarity meets
threshold $\tau$.
The resulting graph is
\[
\mathcal{G}=
\left(
\mathcal{P}\cup\mathcal{E},
E_{PE}\cup E_{\mathrm{co}}\cup E_{\mathrm{sim}}
\right),
\]
where $\mathcal{P}$ and $\mathcal{E}$ denote passage
and entity nodes.
Normalizing each source node's outgoing weights gives
the column-stochastic transition matrix $M$.
Because the graph has no passage--passage edges,
propagation between passages requires intermediate
entity updates.
We next express their contributions as passage-to-passage
connections to avoid these updates online.

\subsubsection{Exact Elimination of Entity Scores}

To express propagation directly between passages,
we start from PPR with restart mass assigned only
to passage nodes.
Entity scores can then be expressed in terms of
passage scores and substituted into the passage
equations, eliminating entity variables while
preserving their contribution to the passage solution.
We formalize this reduction through block elimination,
closely related to stochastic complementation
\cite{meyer1989stochastic}.

\begin{theorem}[Exact Elimination of Entity Scores]

Let \(M\) be the column-stochastic transition matrix of \(\mathcal{G}\). Ordering passage nodes before entity nodes gives
\[
M=
\begin{pmatrix}
0 & M_{PE}\\
M_{EP} & M_{EE}
\end{pmatrix},
\]where \(M_{EP}\) maps passage scores to entities, \(M_{PE}\) maps entity scores to passages, and \(M_{EE}\) propagates scores within the entity layer. Let \(\alpha\in(0,1)\) and
\[
v_0=
\begin{pmatrix}
v_{\mathcal P}\\
0
\end{pmatrix},
\qquad
v_{\mathcal P}\geq 0,\quad
\|v_{\mathcal P}\|_1=1.
\]The passage component of the PPR solution
\[
r=\alpha Mr+(1-\alpha)v_0
\]satisfies
\[
r_{\mathcal P}
=
\alpha W_\alpha r_{\mathcal P}
+(1-\alpha)v_{\mathcal P},
\]where
\[
W_\alpha
=
\alpha M_{PE}
(I-\alpha M_{EE})^{-1}
M_{EP}.
\]
\end{theorem}
\begin{proof}
Expanding the PPR equation by node type gives
\[
r_{\mathcal P}
=
\alpha M_{PE}r_{\mathcal E}
+(1-\alpha)v_{\mathcal P},
\]\[
r_{\mathcal E}
=
\alpha M_{EP}r_{\mathcal P}
+\alpha M_{EE}r_{\mathcal E}.
\]

Since $M_{EE}$ is nonnegative and each column sums to
at most one, its spectral radius satisfies
$\rho(\alpha M_{EE}) \leq \alpha < 1$.
Therefore,
\[
r_{\mathcal E}
=
\alpha(I-\alpha M_{EE})^{-1}
M_{EP}r_{\mathcal P}.
\]Substituting this expression into the passage equation yields the stated result. 
\end{proof}

For a fixed corpus graph and damping factor $\alpha$,
the effective operator $\alpha W_\alpha$ is
query-independent; only the restart vector
$v_{\mathcal{P}}$ depends on the query.
We can therefore precompute the operator for reuse
across queries.
It aggregates entity-mediated walk contributions
rather than defining a separately normalized
passage transition matrix.

\subsubsection{Offline Highway Compilation}

To turn this exact expression into a practical retrieval
index, we approximate the effective operator without
explicitly forming the matrix inverse.
Specifically, we use the Neumann expansion
\[
(I-\alpha M_{EE})^{-1}
=
\sum_{k=0}^{\infty}(\alpha M_{EE})^k.
\]
We truncate the series at order $K$ and sparsify the
computation to obtain
\[
M_{PP}
\approx
\alpha^2 M_{PE}
\left(
\sum_{k=0}^{K}(\alpha M_{EE})^k
\right)
M_{EP}.
\]
Here, $M_{PP}$ denotes the stored sparse approximation
to $\alpha W_\alpha$.

Each term
$\alpha^{k+2}M_{PE}M_{EE}^{k}M_{EP}$
aggregates walks that leave a passage, take $k$ steps
within the entity layer, and return to a passage.
The $k=0$ term captures passage--entity--passage
connections; higher-order terms include additional
entity-to-entity transitions.
Thus, an entry $(M_{PP})_{ij}$ aggregates walk
contributions from passage $p_j$ to passage $p_i$,
forming a weighted \emph{passage highway}.

We evaluate the truncated series using a Horner recurrence,
prune small intermediate values, and discard small final
weights before sparse storage.
Diagonal entries are retained for walks returning to
their starting passage; construction thresholds are
reported in Appendix~\ref{app:implementation}.
The stored operator defines the weighted passage graph,
allowing each online passage-level step to use
precomputed multi-step walk contributions.

\subsection{Online Retrieval Stage}
\label{Retrieval_path}
Online retrieval applies the compiled passage operator to query-specific seeds. The passage-graph configuration (PG) combines DPR, BM25,
and passage-highway propagation (PHP). The dual-layer graph
configuration (DG) additionally enables two entity-level
retrieval paths to provide complementary candidates.
Both configurations share the same compiled passage operator.

\subsubsection{Passage Seeding and Lexical Retrieval}

DPR ranks passages by query--passage embedding cosine
similarity.
Its top-ranked passages provide the seeds for graph
propagation, while a separate candidate list contributes
to the final fusion.
BM25 supplies additional lexical candidates to complement
dense retrieval.

\subsubsection{Fixed-Step Passage-Highway Propagation (PHP)}

Let $S_k(q)$ contain the graph-indexed passages among
DPR's top-$k$ results for query $q$, and let $s(q,p)$
denote query--passage cosine similarity.
We construct the seed vector as
\[
b_p=
\begin{cases}
\displaystyle
\frac{s(q,p)}
{\sum_{p'\in S_k(q)}s(q,p')},
& p\in S_k(q),\\[6pt]
0, & \text{otherwise}.
\end{cases}
\]
Starting from these passage seeds, PHP applies the
compiled operator for a fixed number $T$ of steps:
\[
r^{(0)}=b,\qquad
r^{(t+1)}=M_{PP}r^{(t)}+b,
\quad t=0,\ldots,T-1.
\]
The query-independent restart factor $(1-\alpha)$
is absorbed into the score scale, which does not
affect ranking.

With $T=1$, $b+M_{PP}b$ retains the seed scores and
adds scores propagated from those seeds through
the compiled highways. Thus, one online step can
reach passages connected to the seeds through
multiple entity transitions.

We normalize the final scores by their sum and
select the highest-ranked passages as PHP candidates.
Here, $K$ controls the maximum entity-walk order
compiled offline, whereas $T$ controls the number
of online passage-level propagation steps.
Because $M_{PP}$ already aggregates entity-mediated
walk contributions, PHP maintains and updates only
$|\mathcal{P}|$ passage scores rather than
$|\mathcal{P}|+|\mathcal{E}|$ passage and entity scores.
Its propagation cost is
$O(T(\mathrm{nnz}(M_{PP})+|\mathcal{P}|))$,
compared with
$O(J(\mathrm{nnz}(M)+|\mathcal{P}|+|\mathcal{E}|))$
for $J$ sparse PPR iterations on the original graph,
where $\mathrm{nnz}$ counts nonzero matrix entries.
A sparse compiled operator and a small $T$ therefore
limit online work by avoiding intermediate entity
updates and using fewer propagation steps.

\subsubsection{Optional Entity-Level Retrieval}
To complement passage-level retrieval, DG adds two
retrieval paths over the retained entity layer.
\textbf{Entity Consensus Propagation (ECP)} collects entity
frequencies from a broader DPR passage pool, downweights
entities frequent in the corpus, and projects the scores
back to passages.
\textbf{Entity Graph Propagation (EGP)} initializes entities
using query--entity embedding similarity, propagates
their scores within the entity graph, and projects
them to passages.
Their scoring formulas and budgets are given in
Appendix~\ref{app:implementation}.

\subsubsection{Source-Count Fusion}

Finally, we combine the enabled candidate sources
through source-count fusion to exploit their
complementary evidence coverage.
Each retrieval path contributes one vote to each passage
in its candidate list.
We rank passages by decreasing source count, break ties
by first occurrence (Appendix~\ref{app:entity-fusion}), and retain the
top-ranked passages.
This combines heterogeneous retrieval results without
requiring score calibration.

\section{Experiments}
\label{sec:experiments}

We evaluate HighwayRAG through three research questions:
\textbf{RQ1:} How does HighwayRAG compare with existing
retrievers in evidence coverage and online execution cost?
\textbf{RQ2:} How do highway compilation, propagation
budgets, and complementary retrieval paths contribute
to this quality--cost trade-off?
\textbf{RQ3:} Do the retrieval gains translate into better
answer quality under a shared reranking and generation setup?

\subsection{Experimental Setup}

\paragraph{Datasets.}
We evaluate HighwayRAG on MuSiQue~\cite{trivedi2022musique}, 
HotpotQA~\cite{yang2018hotpotqa}, and 2WikiMultiHopQA (2Wiki)~\cite{ho2020constructing}, following the setup of HippoRAG2~\cite{hipporag2}. We evaluate 1,000 questions from each benchmark,
with corpus statistics reported in \Cref{tab:datasets}. We additionally combine passages from the three benchmarks into a single retrieval corpus of 27,586 passages before
deduplication and evaluate each benchmark's questions against this shared corpus.

\begin{table}[htbp]
\begin{tabular*}{\linewidth}{@{\extracolsep{\fill}}l*{4}{c}@{}}
\toprule
Dataset & Queries & Passages & Hops & Domain \\
\midrule
MuSiQue~\cite{trivedi2022musique} & 1,000 & 11,656 & 2--4 & Wikipedia \\
HotpotQA~\cite{yang2018hotpotqa} & 1,000 & 9,811 & 2 & Wikipedia\\
2Wiki~\cite{ho2020constructing} & 1,000 & 6,119 & 2--4 & Wikipedia\\
Combined & - & 27,586 & 2--4 & Wikipedia \\
\bottomrule
\end{tabular*}
\caption{Evaluation dataset statistics.
The combined count includes duplicate passages across
benchmarks; each benchmark's original question set is
evaluated against the shared corpus.}
\label{tab:datasets}
\end{table}

\paragraph{Metrics.}

We report Recall@20, the fraction of gold supporting
passages retrieved within the top 20, averaged over questions.
On MuSiQue, Root@20 and Hop@20 measure coverage of the
corresponding passage sets defined in
Section~\ref{sec:root-hop}.
For downstream question answering, we report exact match
(EM) and token-level F1, following
HippoRAG2~\cite{hipporag2}.

\paragraph{Baselines.}

We compare against BM25~\cite{robertson1995okapi},
Jina-v3 dense retrieval~\cite{jinaembeddingsv3},
and four structure-augmented retrievers:
PsiRAG~\cite{psirag}, HippoRAG2~\cite{hipporag2},
PropRAG~\cite{prorag}, and LinearRAG~\cite{linearrag}.
PsiRAG uses a hierarchical tree index; the other methods
use graph-based retrieval.
We report PsiRAG's tree configuration in the main
cross-benchmark comparison and additionally evaluate
its agentic configuration on MuSiQue.

To evaluate the contribution of entity-level retrieval,
we compare PG and DG using the same offline index;
DG adds ECP and EGP to the PG retrieval paths
defined in Section~\ref{Retrieval_path}.
For downstream evaluation, we use the same
Qwen3-Reranker-8B~\cite{qwen3embedding}
and GPT-4o-mini~\cite{gpt4omini} across methods:
each retriever supplies 20 passages, the reranker
selects five, and the reader generates the answer.

\paragraph{Implementation.}

We use Jina Embeddings v3~\cite{jinaembeddingsv3}
for embedding-based retrieval across methods.
Retrieval experiments run on a machine equipped with
a single V100S 32GB GPU.
For the controlled MuSiQue experiments, we use
$\alpha=0.5$, $K=6$, and $T=1$ unless otherwise stated.
Original-graph PPR uses an L1 convergence tolerance
of $10^{-6}$ and converges in 15 iterations.

We report amortized retrieval execution time per query,
excluding query encoding.
The controlled comparison additionally reports
propagation-module time and full retrieval latency
for independently executed queries.
Timing protocols are detailed in
Appendix~\ref{app:timing}.

\subsection{Main Results (RQ1)}

\begin{table}[htbp]
\centering
\small
\setlength{\tabcolsep}{3pt}
\begin{tabular*}{\linewidth}{@{\extracolsep{\fill}}l*{4}{c}@{}}
\toprule
\textbf{Method} & \textbf{MuSiQue} & \textbf{HotpotQA} & \textbf{2Wiki} & \textbf{Avg.}\\
\midrule
BM25~\cite{robertson1995okapi} & 53.85 & 89.60 & 67.65 & 70.37\\
Jina-V3~\cite{jinaembeddingsv3} & 68.67 & 91.25 & 76.18 & 78.70\\
PsiRAG (Tree)~\cite{psirag} & 58.90 & 89.65 & 73.12 & 73.89\\
HippoRAG2~\cite{hipporag2} & 74.04 & 94.10 & 89.68 & 85.94\\
PropRAG~\cite{prorag} & \underline{77.82} & 96.10 & 85.62 & 86.51\\
LinearRAG~\cite{linearrag} & 74.13 & 96.40 & 89.80 & 86.78\\
\textbf{HighwayRAG (DG)} & \textbf{80.37}$^\dagger$ & \textbf{97.05} & \underline{96.00}$^\dagger$ & \textbf{91.14}\\
\textbf{HighwayRAG (PG)} & 76.35 & \underline{96.65} & \textbf{96.45} & \underline{89.82}\\
\bottomrule
\end{tabular*}
\caption{Recall@20 (\%) across three multi-hop QA benchmarks.
Avg.\ denotes the arithmetic mean across benchmarks.
Best and second-best results are \textbf{bold} and
\underline{underlined}, respectively.
$\dagger$ indicates a significant improvement over the
strongest competing baseline
(paired bootstrap test, $p<0.05$).}
\label{tab:Retrieval_results}
\end{table}

\begin{table*}[htbp]
\centering
\small
\setlength{\tabcolsep}{3pt}
\begin{tabular*}{\textwidth}{@{\extracolsep{\fill}}cl*{7}{c}@{}}
\toprule
\textbf{Type} & \textbf{Method} & \textbf{Index Time} & \textbf{Input Tokens} & \textbf{Output Tokens} & \textbf{Retrieval Time} & \textbf{Root@20} & \textbf{Hop@20} & \textbf{R@20} \\
\midrule
\multirow{2}{*}{Simple Retrieval} & BM25 & 3.1s & 0 & 0 & 0.5ms & 77.25 & 35.12 & 53.85 \\
& Jina-V3 & 132.1s & 0 & 0 & 0.7ms & 91.70 & 50.72 & 68.67 \\
\midrule
\multirow{2}{*}{TreeRAG} & PsiRAG (Tree) & \multirow{2}{*}{9013.6s} & \multirow{2}{*}{4.5M} & \multirow{2}{*}{0.4M} & 454ms & 82.80 & 39.68 & 58.90 \\
& PsiRAG (Agentic) & & & & 704ms & 87.15 & 61.95 & 72.67 \\
\midrule
\multirow{5}{*}{\textbf{GraphRAG}}
& HippoRAG2 & 5809.2s$^*$ & 9.2M & 3.0M & 2401ms & 92.95 & 59.52 & 74.04 \\
& PropRAG & 6784.7s & 16.5M & 4.6M & 3543ms & \underline{94.65} & 65.50 & \underline{77.82} \\
& LinearRAG & \underline{1333.8s} & \textbf{0} & \textbf{0} & 289ms & \textbf{95.30} & 57.92 & 74.13 \\
& \textbf{HighwayRAG (DG)} & \multirow{2}{*}{\textbf{1295.3s}} & \multirow{2}{*}{\textbf{0}} & \multirow{2}{*}{\textbf{0}} & \underline{4.9ms} & 94.05 & \textbf{70.82} & \textbf{80.37} \\
& \textbf{HighwayRAG (PG)} &  &  &  & \textbf{1.9ms} & 89.45 & \underline{67.10} & 76.35 \\
\bottomrule
\end{tabular*}
\caption{Offline indexing cost, amortized retrieval execution
time, and retrieval coverage on MuSiQue. Retrieval time is
reported per query and excludes query encoding. Recall scores
are percentages; M denotes millions of tokens. PG and DG
share the same index. Best and second-best results among
graph-based methods are \textbf{bold} and \underline{underlined}.
$^*$ marks HippoRAG2's indexing time excluding LLM calls. HippoRAG2 and PropRAG indexing token counts are taken
from their original papers.}

\label{tab:combined_cost_recall}
\end{table*}

\begin{table*}[htbp]
\centering
\small
\setlength{\tabcolsep}{3pt}
\begin{tabular*}{\textwidth}{@{\extracolsep{\fill}}l*{11}{c}@{}}
\toprule
\multirow{2}{*}{\textbf{Method}}
& \multicolumn{5}{c}{\textbf{MuSiQue}}
& \multicolumn{3}{c}{\textbf{HotpotQA}}
& \multicolumn{3}{c}{\textbf{2Wiki}} \\
\cmidrule(lr){2-6}
\cmidrule(lr){7-9}
\cmidrule(lr){10-12}
& R@5 & R@20 & Root@20 & Hop@20 & Time
& R@5 & R@20 & Time
& R@5 & R@20 & Time \\
\midrule
LinearRAG
& 46.66 & 64.34 & 79.15 & 54.30 & 1836.9
& 66.15 & 86.70 & 2193.1
& \textbf{76.15} & 88.72 & 1678.3 \\

HighwayRAG (DG)
& \textbf{54.28} & \textbf{75.29}
& \textbf{92.00} & \textbf{62.65} & 11.1
& 81.65 & \textbf{95.15} & 11.6
& 72.30 & 94.07 & 11.7 \\

HighwayRAG (PG)
& 53.67 & 71.72 & 87.75 & 59.48 & \textbf{3.0}
& \textbf{82.95} & 94.20 & \textbf{2.9}
& 71.67 & \textbf{94.30} & \textbf{2.9} \\
\bottomrule
\end{tabular*}
\caption{Retrieval recall (\%) and amortized retrieval time
(ms/query) on passages pooled
from all three benchmarks, using each benchmark's original
questions. Root/Hop metrics are reported for MuSiQue.
Best results are \textbf{bold}.}
\label{tab:combined_results}
\end{table*}

\subsubsection{Retrieval Performance.}

\Cref{tab:Retrieval_results} first compares overall supporting-passage coverage.
HighwayRAG (DG) achieves the highest average Recall@20
of 91.14\%, compared with 86.78\% for LinearRAG,
the strongest competing baseline.
PG also exceeds all competing baselines on average,
reaching 89.82\%, and obtains the highest Recall@20
on 2WikiMultiHopQA.
Thus, strong coverage is already achieved through
passage-level retrieval, while the additional benefit
of entity-level paths varies across datasets.

\subsubsection{Root/Hop Decomposition.}

To identify which evidence accounts for these gains,
\Cref{tab:combined_cost_recall} decomposes coverage into root and hop passages
on MuSiQue.
PG achieves 67.10\% Hop@20, compared with 50.72\%
for DPR, while DG further increases it to 70.82\%,
exceeding PropRAG by 5.32 percentage points.
In contrast, DG's Root@20 is 94.05\%, below
LinearRAG's 95.30\%.
The coverage advantage is therefore concentrated
in dependent hop evidence, consistent with the
motivation for graph-based evidence expansion.

\subsubsection{Time Analysis.}

We next examine the retrieval cost of achieving
this coverage.
Under the batch timing protocol in \Cref{tab:combined_cost_recall},
DG requires 4.9 ms per query, compared with
289 ms for LinearRAG, the fastest competing
graph-based baseline.
PG reduces retrieval time further to 1.9 ms,
approximately $152\times$ faster than LinearRAG,
while achieving higher Recall@20.
Both configurations share an index constructed
in 1,295.3 s without generative LLM calls.
Together, these results show that HighwayRAG
achieves strong evidence coverage at substantially
lower online retrieval cost.

\subsubsection{Retrieval on the Combined Corpus}

To examine whether this advantage persists in a larger
retrieval pool, we combine passages from all three
benchmarks while retaining their original question sets.
On this shared corpus, PG retrieves in 2.9--3.0 ms
per query and exceeds LinearRAG's Recall@20 on
all three question sets, with a speedup of over
$550\times$ under the reported timing protocol
(\Cref{tab:combined_results}).
DG further improves coverage on MuSiQue and HotpotQA,
at a higher retrieval cost of 11.1--11.7 ms per query.
Thus, passage-level retrieval retains its quality--cost
advantage in the enlarged corpus.

\subsection{Ablation Studies (RQ2)}

\begin{table}[htbp]
\centering
\small
\setlength{\tabcolsep}{3pt}

\begin{tabular*}{\linewidth}{
    @{\extracolsep{\fill}}lrrr@{}
}
\toprule
Propagation & Module (ms) & Batch (ms/q) & Single (ms) \\
\midrule
Original-graph PPR
& 5.020 & 5.970 & 6.569 \\
Highway ($K=6,T=1$)
& \textbf{0.378} & \textbf{1.483} & \textbf{2.242} \\
\bottomrule
\end{tabular*}

\par\nobreak
{\footnotesize (a) Propagation and retrieval time.\par}

\vspace{6pt}

\begin{tabular*}{\linewidth}{
    @{\extracolsep{\fill}}lrrr@{}
}
\toprule
Propagation & R@20 (\%) & Root@20 (\%) & Hop@20 (\%) \\
\midrule
No propagation
& 68.58 & \textbf{93.80} & 48.43 \\
Compiled ($K=0$)
& 75.29 & 89.65 & 64.90 \\
Compiled ($K=1$)
& 75.99 & 89.45 & 66.30 \\
Compiled ($K=2$)
& 76.22 & 89.45 & 66.77 \\
Compiled ($K=3$)
& 76.32 & 89.45 & 67.07 \\
Highway ($K=6$, default)
& 76.35 & 89.45 & 67.10 \\
Original-graph PPR
& \textbf{76.53} & 89.55 & \textbf{67.37} \\
\bottomrule
\end{tabular*}

\par\nobreak
{\footnotesize
(b) Retrieval quality; compiled configurations use $T=1$.
\par}

\caption{Controlled propagation comparison on MuSiQue
with ECP and EGP disabled.
Module reports mean time for propagation, normalization,
and candidate sorting from precomputed seeds.
Batch and Single report full retrieval execution time:
amortized per-query time and mean independent-query
latency, respectively, excluding query encoding.
Best values in each metric are \textbf{bold}.}
\label{tab:compilation}
\end{table}

\paragraph{Offline compilation: quality and retrieval cost.}
The preceding comparisons establish the system-level
quality--cost advantage.
To isolate the contribution of compilation, we fix
the MuSiQue graph, damping factor, DPR seeds,
candidate budgets, and fusion rule, and disable
ECP and EGP.
Table~\ref{tab:compilation} compares compiled passage
propagation with passage-seeded PPR run to convergence
on the original graph.
With $K=6$ and a single online step,
Table~\ref{tab:compilation}(a) shows that compilation
reduces propagation-module time from 5.020 to
0.378 ms per query, a $13.3\times$ speedup.
Full retrieval is $4.0\times$ faster under batched
execution and $2.9\times$ faster for independent queries.
Meanwhile, Table~\ref{tab:compilation}(b) shows that
Recall@20 and Hop@20 decrease by only 0.18 and
0.27 percentage points, respectively.
Thus, offline compilation substantially reduces
online retrieval cost while retaining nearly
the same evidence coverage.

We next examine how the compilation order $K$
affects retrieval coverage, keeping the online
propagation budget fixed at $T=1$.
Even $K=0$, which includes only
passage--entity--passage walks, raises Hop@20 from
48.43\% without propagation to 64.90\%.
Including longer walks increases Hop@20 to 67.07\%
at $K=3$, while $K=6$ adds only 0.03 percentage points.
Thus, increasing the compilation order mainly
improves hop coverage, with gains largely
saturating by $K=3$.
At the default $K=6$, compiling the passage operator
takes 1.5 s, and the resulting operator occupies
1.36 MB on MuSiQue.

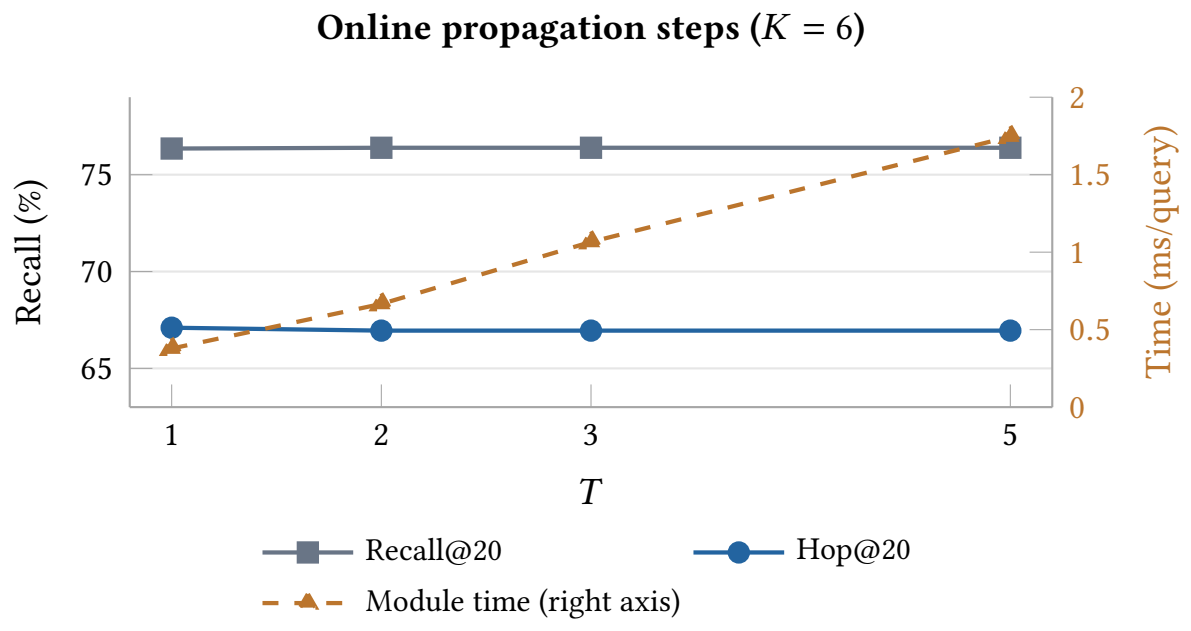
\begin{figure}[!t]
\centering
\begingroup
\definecolor{budgetBlue}{HTML}{2364A0}
\definecolor{budgetGray}{HTML}{697586}
\definecolor{budgetOrange}{HTML}{BB752D}

\pgfplotsset{budgetAxis/.style={
  scale only axis,
  width=.72\linewidth,
  height=2.05cm,
  font=\footnotesize,
  tick label style={font=\scriptsize},
  title style={font=\footnotesize\bfseries},
  axis line style={black!35},
  tick style={black!35},
  axis x line*=bottom,
  axis y line*=left,
  ymajorgrids,
  grid style={black!10},
  scaled ticks=false,
  enlargelimits=false,
  xmin=.8,xmax=5.2,
  every axis plot/.append style={
    line width=.8pt,
    mark size=1.7pt
  }
}}

\centering
\begin{tikzpicture}
\begin{axis}[
  budgetAxis,
  name=recallAxis,
  title={Online propagation steps ($K=6$)},
  xtick={1,2,3,5},
  xlabel={$T$},
  ymin=63,ymax=79,
  ytick={65,70,75},
  ylabel={Recall (\%)},
  legend columns=2,
  legend style={
    draw=none,
    font=\scriptsize,
    cells={anchor=west},
    at={(.5,-.35)},
    anchor=north
  }
]
\addplot[color=budgetGray,mark=square*]
  coordinates {
    (1,76.35) (2,76.39) (3,76.39) (5,76.39)
  };
\addlegendentry{Recall@20}

\addplot[color=budgetBlue,mark=*]
  coordinates {
    (1,67.10) (2,66.95) (3,66.95) (5,66.95)
  };
\addlegendentry{Hop@20}

\addlegendimage{
  color=budgetOrange,
  dashed,
  mark=triangle*,
  line width=.8pt
}
\addlegendentry{Module time (right axis)}
\end{axis}

\begin{axis}[
  budgetAxis,
  at={(recallAxis.south west)},
  anchor=south west,
  axis x line=none,
  axis y line*=right,
  xtick=\empty,
  ymin=0,ymax=2,
  ytick={0,.5,1,1.5,2},
  ymajorgrids=false,
  ylabel={Time (ms/query)},
  ylabel style={text=budgetOrange},
  yticklabel style={
    text=budgetOrange,
    font=\scriptsize
  }
]
\addplot[
  color=budgetOrange,
  dashed,
  mark=triangle*,
  mark size=2pt
]
  coordinates {
    (1,0.378) (2,0.666) (3,1.066) (5,1.746)
  };
\end{axis}
\end{tikzpicture}
\par
\endgroup
\caption{Effect of online propagation steps on MuSiQue
under the PG configuration with $K=6$.
Recall@20 and Hop@20 use the left axis;
the dashed curve shows mean propagation-module time
on the right axis.}
\label{fig:propagation-budgets}
\end{figure}

\begin{table*}[htbp]
\centering
\small
\begin{tabular*}{\textwidth}{@{\extracolsep{\fill}}l*{9}{c}@{}}
\toprule
\multirow{2}{*}{\textbf{Configuration}} & \multicolumn{4}{c}{\textbf{MuSiQue}} & \multicolumn{2}{c}{\textbf{HotpotQA}} & \multicolumn{2}{c}{\textbf{2Wiki}} & \multirow{2}{*}{\textbf{Avg. R@20}} \\
\cmidrule(lr){2-5} \cmidrule(lr){6-7} \cmidrule(lr){8-9}
& Recall@20 & Root@20 & Hop@20 & Time & Recall@20 & Time & Recall@20 & Time & \\
\midrule
All 5 paths & \textbf{80.37} & \textbf{94.05} & \textbf{70.82} & 4.9ms & 97.05 & 4.3ms & 96.00 & 2.8ms & \textbf{91.14} \\
w/o DPR in fusion & 79.28 & 92.65 & 70.07 & 4.8ms & 96.80 & 4.5ms & \textbf{96.77} & 2.8ms & 90.95 \\
w/o PHP & 71.73 & 93.60 & 54.92 & 4.3ms & 93.65 & 3.9ms & 79.75 & 2.6ms & 81.71 \\
w/o ECP & 78.47 & 91.55 & 69.05 & \textbf{3.1ms} & \textbf{97.10} & 2.9ms & 96.35 & \textbf{2.0ms} & 90.64 \\
w/o EGP & 78.36 & 92.20 & 68.62 & \textbf{3.1ms} & 96.75 & \textbf{2.8ms} & 95.47 & \textbf{2.0ms} & 90.19 \\
w/o BM25 & 78.07 & 91.00 & 69.07 & 4.2ms & 96.50 & 3.8ms & 96.40 & 2.5ms & 90.32 \\
\bottomrule
\end{tabular*}
\caption{Retrieval-path ablation of HighwayRAG (DG).
Each ablation row disables one candidate source.
The DPR ablation removes its fusion candidates while
retaining DPR-based seeding.
Recall scores are percentages; time is amortized
retrieval execution time per query, excluding query
encoding. Best results are \textbf{bold}.}
\label{tab:path_ablation_combined}
\end{table*}

\begin{table*}[t]
\centering
\small
\setlength{\tabcolsep}{4pt}
\begin{tabular*}{\textwidth}{@{\extracolsep{\fill}}l*{10}{c}@{}}
\toprule
& \multicolumn{3}{c}{\textbf{MuSiQue}}
& \multicolumn{3}{c}{\textbf{HotpotQA}}
& \multicolumn{3}{c}{\textbf{2Wiki}}
& \textbf{Avg.} \\
\cmidrule(lr){2-4}
\cmidrule(lr){5-7}
\cmidrule(lr){8-10}
\textbf{Method}
& R@5 & EM & F1
& R@5 & EM & F1
& R@5 & EM & F1
& \textbf{F1} \\
\midrule
None $^\ast$
& -- & 11.20 & 22.00
& -- & 28.60 & 41.00
& -- & 30.20 & 36.30
& 33.10 \\

Jina-V3 (+rerank)
& 62.28 & 29.60 & 42.61
& 89.30 & 53.60 & 68.28
& 73.55 & 50.00 & 56.93
& 55.94 \\

HippoRAG2 (+rerank)
& 65.24 & 30.80 & 44.20
& 91.70 & 55.70 & 69.87
& 80.80 & 55.80 & 63.28
& 59.12 \\

LinearRAG (+rerank)
& 65.62 & 31.70 & 44.20
& 93.35 & 58.00 & 72.18
& 80.60 & 55.00 & 63.01
& 59.80 \\

PropRAG (+rerank)
& 67.52 & 32.60 & \textbf{47.07}
& 93.60 & 57.20 & 71.71
& 79.00 & 54.70 & 62.22
& 60.33 \\

PsiRAG (Tree)
& 56.19 & 22.30 & 29.39
& 88.45 & 54.60 & 66.90
& 71.37 & 39.10 & 42.36
& 46.22 \\

\textbf{HighwayRAG (DG)}
& \textbf{68.93}$^\dagger$ & \textbf{33.70} & 46.91
& \textbf{94.05} & \textbf{58.10} & \textbf{73.18}
& \textbf{83.57}$^\dagger$ & \textbf{56.00}
& \textbf{65.41}$^\dagger$
& \textbf{61.83} \\
\bottomrule
\end{tabular*}

\caption{Reranked retrieval coverage and answer quality
with a shared Qwen3-Reranker-8B and GPT-4o-mini reader.
The reranker selects five of the 20 retrieved passages;
R@5 measures their supporting-passage coverage.
HighwayRAG uses DG; None denotes no retrieval.
Scores are percentages; Avg. F1 is the arithmetic mean
across benchmarks.
Best results are \textbf{bold}; $^\ast$ marks results
reported by HippoRAG2, and $^\dagger$ indicates
significance over the strongest competing baseline
(paired bootstrap test, $p<0.05$).}
\label{tab:main_results_full}
\end{table*}

\paragraph{Online propagation steps.}
With the passage graph compiled at $K=6$, we next
vary the number of online propagation steps in
the PG configuration
(\Cref{fig:propagation-budgets}).
Increasing $T$ from 1 to 5 changes Recall@20 only
from 76.35\% to 76.39\%, while Hop@20 decreases
slightly from 67.10\% to 66.95\%.
Meanwhile, mean propagation-module time rises from
0.378 to 1.746 ms per query.
Additional steps therefore increase online cost
with little improvement in evidence coverage,
supporting a single propagation step in the
default configuration.
Full budget results are reported in Appendix~\ref{app:budgets}.

\paragraph{Retrieval path ablation.}

Finally, we examine whether PHP remains an important
coverage source in the full DG configuration (\Cref{tab:path_ablation_combined}).
Removing PHP produces the largest decrease in average
Recall@20, from 91.14\% to 81.71\%.
On MuSiQue, Hop@20 falls from 70.82\% to 54.92\%,
while retrieval time decreases by only 0.6 ms.
PHP therefore contributes substantial hop coverage
at a small additional online cost.

By comparison, removing DPR candidates from fusion,
while retaining DPR seeding, reduces average Recall@20
by 0.19 percentage points; removing BM25 reduces it
by 0.82 points.
ECP and EGP provide additional coverage on MuSiQue,
with dataset-dependent effects elsewhere.
Additional fusion and graph-construction ablations
are reported in Appendix~\ref{Fusion and Graph Construction}.

Together, these results show that compiled passage
propagation retains coverage close to original-graph
PPR at lower online cost, requires few online steps,
and remains a major source of hop-evidence coverage
in DG. This supports moving entity-mediated walk
aggregation offline while retaining efficient
passage-level propagation for each query.

\subsection{ End-to-End RAG Performance (RQ3)}

To determine whether the retrieval improvements benefit
answer generation, we evaluate the retrieved candidates
with a shared reranker and reader (\Cref{tab:main_results_full}).
HighwayRAG (DG) achieves the highest average answer F1
of 61.83, compared with 60.33 for PropRAG and 59.80
for LinearRAG, and the highest EM on all three benchmarks.
These results show that the retrieval gains translate
into stronger average answer quality under the same
downstream setup.

\section{Conclusion}

We presented HighwayRAG, which compiles entity-mediated PPR
walks into passage highways, enabling inexpensive passage
seeding and fixed-step graph propagation to reduce online
retrieval cost.
A controlled comparison shows that this design substantially
reduces retrieval time while retaining coverage close to
converged original-graph PPR.
Across three multi-hop QA benchmarks and their combined
corpus, HighwayRAG achieves strong retrieval coverage at
substantially lower online cost than competing graph-based
retrievers.
With a shared reranker and reader, it also achieves the
highest average answer F1 among the evaluated methods
on the three benchmarks.

\section{Limitations}

Our evaluation covers three Wikipedia-based multi-hop QA
benchmarks and their combined corpus; performance on
larger or domain-specific collections remains to be
established. HighwayRAG prioritizes supporting-passage
coverage and retrieval efficiency. Its pre-reranking
Recall@5 remains below some graph-based baselines,
indicating that improved top-20 coverage does not
consistently yield better ranking at smaller retrieval
budgets.

\clearpage
\bibliographystyle{ACM-Reference-Format}
\bibliography{references2}
\appendix

\section{Implementation Details}
\label{app:implementation}

\subsection{Construction and Retrieval Settings}

Table~\ref{tab:implementation_params} summarizes the settings
used in the controlled MuSiQue experiments, together with
the entity-path settings used by DG. The controlled propagation
comparisons disable ECP and EGP. The budget experiments vary
$K$ or $T$ while keeping the remaining settings fixed.

\begin{table}[t]
\centering
\small
\setlength{\tabcolsep}{4pt}

\begin{tabular*}{\linewidth}{
    @{\extracolsep{\fill}}lr@{}
}
\toprule
Parameter & Value \\
\midrule
Named-entity / noun-chunk weights & 1.5 / 0.5 \\
Entity passage-frequency range & $[2,50]$ \\
Entity KNN budget / similarity threshold & 100 / 0.8 \\
Damping factor $\alpha$ & 0.5 \\
Compilation order $K$ & 6 \\
Intermediate Horner pruning threshold & $10^{-4}$ \\
Compiled passage-weight threshold & $10^{-3}$ \\
\midrule
PHP seed passages / online steps $T$ & 3 / 1 \\
ECP DPR pool size & 30 \\
EGP entity seeds / order $L$ & 2 / 1 \\
Candidate budgets & 10 / 15 / 30 / 30 / 30 \\
BM25 $k_1$ / $b$ & 1.2 / 0.75 \\
BM25 minimum token length & 4 \\
Final retrieval budget & 20 \\
\bottomrule
\end{tabular*}
\caption{Construction and retrieval settings on MuSiQue.
Candidate budgets are listed in the order
DPR/PHP/ECP/EGP/BM25.}
\label{tab:implementation_params}
\end{table}

\subsection{Entity-Level Scoring and Fusion}
\label{app:entity-fusion}

\paragraph{Entity Consensus Propagation (ECP)}
Let $\mathcal{D}_{30}(q)$ denote the DPR top-30 pool and
$\mathcal{E}(p)$ the indexed entities of passage $p$.
ECP aggregates entity occurrences and downweights
frequent entities:
\[
c_e(q)=
\sum_{p\in\mathcal{D}_{30}(q)}
\mathbf{1}[e\in\mathcal{E}(p)],
\qquad
u_e(q)=\frac{c_e(q)}{1+\log(1+d_e)},
\]
where $d_e$ is the corpus passage-occurrence count
recorded during extraction. Passage scores are obtained by
\[
s_{\mathrm{ECP}}=\widetilde{M}_{PE}u,
\qquad
\widetilde{M}_{PE}=\alpha(1-\alpha)M_{PE}.
\]
The aggregation pool is larger than the DPR candidate list
used in fusion. Projection includes contributions from a
passage's own extracted entities.

\paragraph{Entity Graph Propagation (EGP)}
For EGP, $v_E$ assigns nonnegative query--entity cosine
scores to the two highest-ranked entity seeds and zero
to other entities. Its passage scores are
\[
s_{\mathrm{EGP}}=
\widetilde{M}_{PE}
\sum_{\ell=0}^{L}(\alpha M_{EE})^\ell v_E.
\]
With $L=1$, this combines direct entity-to-passage
projection with one entity-to-entity propagation step.

\paragraph{Candidate fusion}
Each enabled retrieval path contributes one vote to each
passage in its candidate list. Candidates are ranked by
decreasing vote count. Ties preserve the first occurrence
when the lists are traversed in the order DPR, PHP, ECP,
EGP, and BM25, skipping disabled paths. The first 20
passages are returned.

\subsection{Index Statistics}

\begin{table}[htbp]
\begin{tikzpicture}[x=1cm,y=1cm,font=\sffamily\footnotesize]
\path[use as bounding box] (0,0) rectangle (8.45,4.75);
\node[font=\sffamily\footnotesize\bfseries] at (2.35,4.50) {MuSiQue};
\node[font=\sffamily\footnotesize\bfseries] at (4.04,4.50) {HotpotQA};
\node[font=\sffamily\footnotesize\bfseries] at (5.67,4.50) {2Wiki};
\node[font=\sffamily\footnotesize\bfseries] at (7.51,4.50) {Combined};
\draw[black!50] (0,4.25)--(8.4,4.25);
\fill[hrBlue!7] (0,3.780) rectangle (8.4,4.160);
\node[anchor=west,text=hrBlue,font=\sffamily\footnotesize\bfseries] at (.05,3.97) {Compiled passage graph};
\node[anchor=west] at (.05,3.43) {Passage};
\node[anchor=east] at (3.13,3.43) {11{,}653};
\node[anchor=east] at (4.83,3.43) {9{,}790};
\node[anchor=east] at (6.49,3.43) {6{,}064};
\node[anchor=east] at (8.35,3.43) {27{,}493};
\node[anchor=west] at (.05,2.94) {P–P entries};
\node[anchor=east] at (3.13,2.94) {215{,}916};
\node[anchor=east] at (4.83,2.94) {177{,}461};
\node[anchor=east] at (6.49,2.94) {150{,}767};
\node[anchor=east] at (8.35,2.94) {451{,}829};
\fill[hrBlue!7] (0,2.010) rectangle (8.4,2.390);
\node[anchor=west,text=hrBlue,font=\sffamily\footnotesize\bfseries] at (.05,2.2) {Entity layer and cross-layer edges};
\node[anchor=west] at (.05,1.66) {Entity};
\node[anchor=east] at (3.13,1.66) {102{,}665};
\node[anchor=east] at (4.83,1.66) {103{,}146};
\node[anchor=east] at (6.49,1.66) {54{,}140};
\node[anchor=east] at (8.35,1.66) {239{,}009};
\node[anchor=west] at (.05,1.17) {P--E edges};
\node[anchor=east] at (3.13,1.17) {164{,}424};
\node[anchor=east] at (4.83,1.17) {159{,}561};
\node[anchor=east] at (6.49,1.17) {83{,}339};
\node[anchor=east] at (8.35,1.17) {407{,}129};
\node[anchor=west] at (.05,0.68) {E--E edges};
\node[anchor=east] at (3.13,0.68) {3{,}049{,}252};
\node[anchor=east] at (4.83,0.68) {2{,}538{,}992};
\node[anchor=east] at (6.49,0.68) {1{,}389{,}658};
\node[anchor=east] at (8.35,0.68) {8{,}334{,}604};
\draw[black!50] (0,.36)--(8.4,.36);
\end{tikzpicture}
\caption{Shared index statistics for PG and DG.
P--P entries count stored nonzero weights in the compiled
passage operator, including self-loops.
P--E and E--E denote passage--entity and entity--entity
edges, respectively.}
\label{tab:index_stats}
\end{table}

Table~\ref{tab:index_stats} reports the shared index used by
PG and DG. Passage counts refer to nodes represented in the
graph index. On MuSiQue, the compiled passage operator has
215,916 nonzero entries, comprising 204,263 off-diagonal
entries and 11,653 diagonal entries.

\section{Additional Experimental Results}
\label{app:additional-results}

\subsection{Propagation Budgets}
\label{app:budgets}

\begin{table}[htbp]
\centering
\small
\setlength{\tabcolsep}{3pt}
\begin{tabular*}{\linewidth}{@{\extracolsep{\fill}}cccccc@{}}
\toprule
$K$ & R@20 & Hop@20 & NNZ & MB & Time (s) \\
\midrule
0 & 75.29 & 64.90 & 135,514 & 0.79 & 0.1 \\
1 & 75.99 & 66.30 & 195,774 & 1.23 & 0.4 \\
2 & 76.22 & 66.77 & 210,528 & 1.32 & 0.6 \\
3 & 76.32 & 67.07 & 214,488 & 1.35 & 0.8 \\
6 & 76.35 & 67.10 & 215,916 & 1.36 & 1.5 \\
\bottomrule
\end{tabular*}
\caption{Compilation depth on MuSiQue at $T=1$.
Recall scores are percentages. NNZ counts stored nonzero
entries, including diagonal entries. Size is the compiled operator's storage footprint;
time is its compilation time.}
\label{tab:compilation-budget}
\end{table}

\begin{table}[htbp]
\centering
\small
\begin{tabular*}{\linewidth}{@{\extracolsep{\fill}}cccc@{}}
\toprule
$T$ & R@20 & Hop@20 & Module (ms/query) \\
\midrule
0 & 61.65 & 40.92 & -- \\
1 & 76.35 & 67.10 & 0.378 \\
2 & 76.39 & 66.95 & 0.666 \\
3 & 76.39 & 66.95 & 1.066 \\
5 & 76.39 & 66.95 & 1.746 \\
\bottomrule
\end{tabular*}
\caption{Online propagation budget on MuSiQue at $K=6$.
Recall scores are percentages. Mean module time uses
the same timing boundary as Table~\ref{tab:compilation};
$T=0$ timing is not reported.}
\label{tab:online-budget}
\end{table}

We fix the MuSiQue graph, DPR seeds, candidate budgets,
and fusion rule, and disable ECP and EGP.
Table~\ref{tab:compilation-budget} varies $K$ at $T=1$;
Table~\ref{tab:online-budget} varies $T$ at $K=6$.
Compilation time measures only the construction of
the compiled passage operator.
At $T=0$, the propagation source ranks candidates using
the seed vector and still participates in fusion;
this differs from removing the source.

\subsection{Retrieval Timing}
\label{app:timing}

\begin{table}[htbp]
\centering
\small
\setlength{\tabcolsep}{4pt}
\begin{tabular*}{\linewidth}{@{\extracolsep{\fill}}lrrrr@{}}
\toprule
& Batch & \multicolumn{3}{c}{Single query} \\
\cmidrule(lr){3-5}
Configuration & Mean & Mean & P50 & P95 \\
\midrule
PG & 1.483 & 2.242 & 2.211 & 2.570 \\
DG & 5.034 & 5.777 & 5.724 & 6.540 \\
Original-graph PPR & 5.970 & 6.569 & 6.531 & 6.969 \\
\bottomrule
\end{tabular*}
\caption{Retrieval execution time on MuSiQue, excluding
query encoding. Batch is mean amortized time in ms/query.
Single-query columns report mean, P50, and P95 latency
in ms.}
\label{tab:retrieval-timing}
\end{table}

Propagation-module timings exclude seed construction
and include propagation, normalization, and candidate sorting.
Table~\ref{tab:retrieval-timing} reports full retrieval execution times on
1,000 MuSiQue queries after warm-up. Batch time is
the wall-clock duration of the complete batch retrieval call
divided by the number of queries, averaged over five runs.
Single-query measurements execute each query independently,
including GPU scoring and synchronization; P50 and P95 refer
to these measurements. Both settings exclude query encoding.
The measured implementation computes query--entity scores
for both PG and DG, and this cost is included. These repeated measurements are reported separately from
the timings collected in the main benchmark runs.

\subsection{Fusion and Graph Construction}
\label{Fusion and Graph Construction}
\begin{table}[htbp]
\centering
\begin{tabular*}{\linewidth}{@{\extracolsep{\fill}}lcccc@{}}
\toprule
Method & MuSiQue & HotpotQA & 2Wiki & Avg. \\
\midrule
RRF ($k=40$) & 80.02 & 97.35 & 93.30 & 90.22 \\
RRF ($k=60$) & 80.16 & 97.40 & 93.73 & 90.43 \\
RRF ($k=80$) & 79.87 & \textbf{97.45} & 93.63 & 90.32 \\
\midrule
\textbf{vote (ours)} & \textbf{80.37} & 97.05 & \textbf{96.00} & \textbf{91.14} \\
\bottomrule
\end{tabular*}
\caption{Recall@20 (\%) with source-count voting and RRF.
$k$ is the RRF ranking constant; Avg.\ is the mean across
the three benchmarks. Best values are bold.}
\label{tab:fusion-ablation}
\end{table}

\paragraph{Fusion.}
Table~\ref{tab:fusion-ablation} compares source-count voting
with reciprocal rank fusion (RRF)~\cite{cormack2009rrf}.
Voting achieves the highest average Recall@20, 91.14,
versus 90.43 for the best evaluated RRF setting, although
RRF performs better on HotpotQA.

\begin{figure}[t]
\centering
\begin{tikzpicture}
\begin{axis}[hrAxis,width=8.1cm,height=5.0cm,
 xmin=0,xmax=4,ymin=-0.43,ymax=1.42,
 xtick={0,1,2,3,4},xticklabels={NER,+Noun,+Type,+Sim.,+Filter},
 ytick={-0.4,0,0.4,0.8,1.2},ymajorgrids,
 ylabel={$\Delta$ Recall@20 (pp)},
 legend columns=2,legend style={at={(0.5,1.04)},anchor=south},
 clip=false]
\addplot[hrBlue,semithick,mark=*,mark size=1.8pt] coordinates {(0,0)(1,.74)(2,.87)(3,.80)(4,1.21)};
\addlegendentry{MuSiQue (79.16)}
\addplot[hrPurple,semithick,dashed,mark=triangle*,mark size=2pt] coordinates {(0,0)(1,.75)(2,.90)(3,.90)(4,1.00)};
\addlegendentry{HotpotQA (96.05)}
\addplot[hrTeal,semithick,dashdotted,mark=square*,mark size=1.6pt] coordinates {(0,0)(1,-.32)(2,-.14)(3,-.14)(4,.03)};
\addlegendentry{2Wiki (95.97)}
\addplot[black!85,very thick,mark=diamond*,mark size=2.1pt] coordinates {(0,0)(1,.39)(2,.5433333333)(3,.52)(4,.7466666667)};
\addlegendentry{Avg. (90.39)}
\node[black!85,anchor=north east,font=\sffamily\footnotesize\bfseries] at (axis cs:3.95,.72) {+0.75};
\node[hrBlue,anchor=south east,font=\sffamily\footnotesize] at (axis cs:3.95,1.22) {+1.21};
\node[hrPurple,anchor=north east,font=\sffamily\footnotesize] at (axis cs:3.95,.98) {+1.00};
\node[hrTeal,anchor=south east,font=\sffamily\footnotesize] at (axis cs:3.95,.05) {+0.03};
\end{axis}
\end{tikzpicture}
\caption{Cumulative graph-construction ablation.
Changes in Recall@20 are measured in percentage points
relative to NER-only construction. Parentheses give
NER-only scores; Avg.\ denotes the three-dataset mean.}
\label{fig:construction-ablation}
\end{figure}
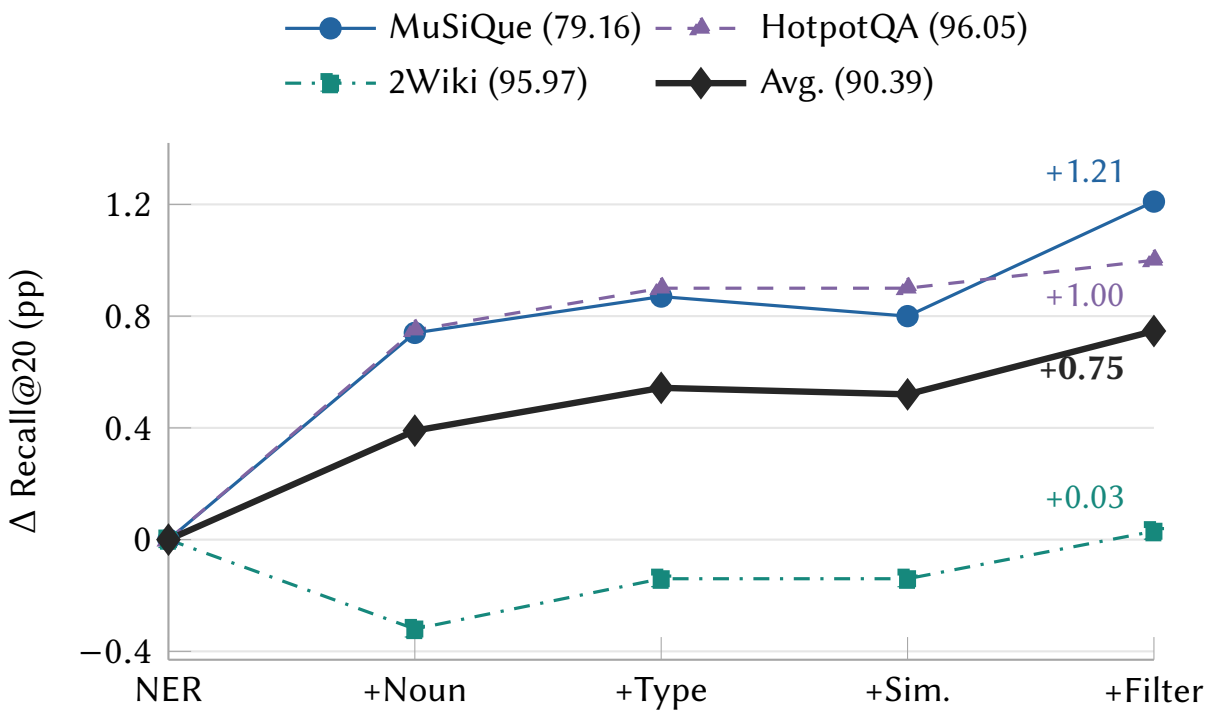

\paragraph{Graph construction.}

Figure~\ref{fig:construction-ablation} evaluates cumulative
construction choices starting from an NER-only graph:
adding noun chunks, applying entity-type weights, adding
similarity edges, and filtering entities by passage
frequency. The full configuration improves Recall@20 over
NER-only by 1.21, 1.00, and 0.03 percentage points on
MuSiQue, HotpotQA, and 2WikiMultiHopQA, respectively.
Intermediate changes vary across datasets.

\subsection{Performance across Evidence Structures}
\label{app:evidence-structures}
\begin{figure}[htbp]
\centering
\input{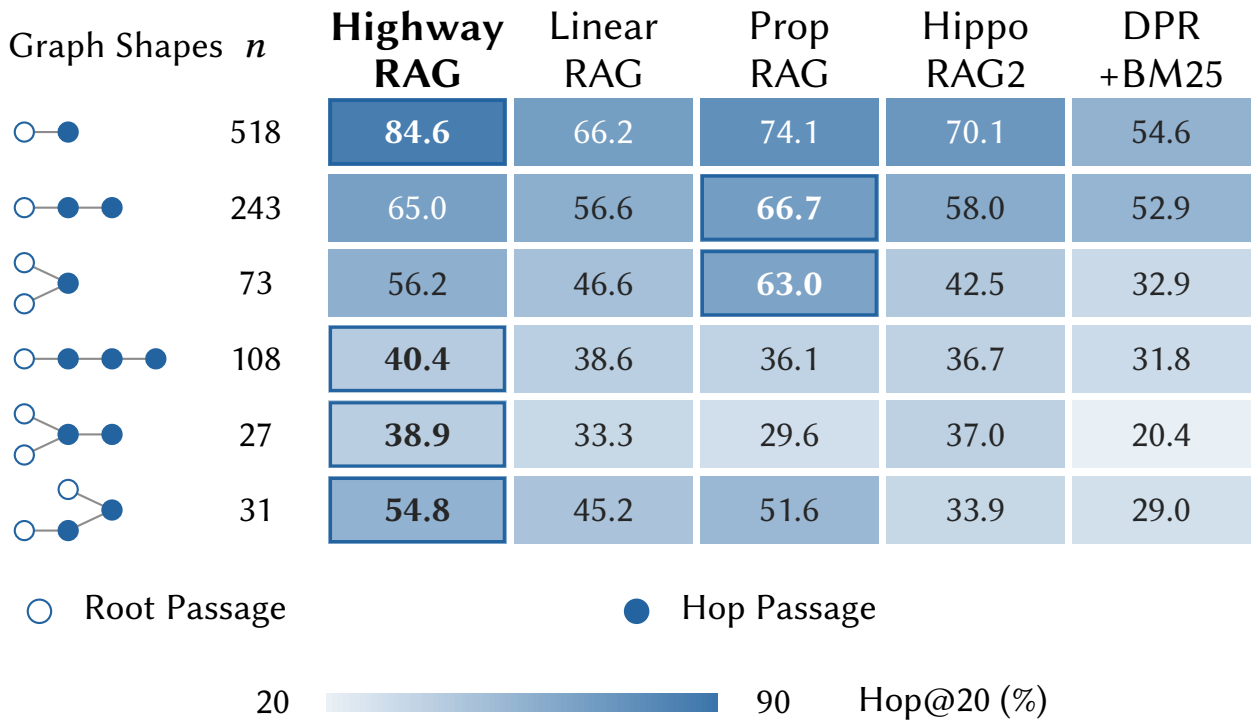}
\caption{Hop@20 (\%) across MuSiQue reasoning graph
shapes. HighwayRAG uses DG; $n$ denotes the number of
questions in each group. White and blue nodes represent
root and hop passages, respectively. Outlined cells
indicate the highest score in each row.}
\label{fig:reasoning-topologies}
\end{figure}

\paragraph{Reasoning topologies.}
Figure~\ref{fig:reasoning-topologies} groups MuSiQue
questions by their annotated reasoning dependencies.
HighwayRAG (DG) achieves higher Hop@20 than DPR+BM25
across all six groups, with the highest score among
the evaluated methods in four groups.
Its advantage therefore extends across multiple
dependency structures, although PropRAG performs better
in the other two groups.

\begin{figure*}[htbp]
  \centering
  \includegraphics[width=0.95\textwidth, height=6cm, keepaspectratio]{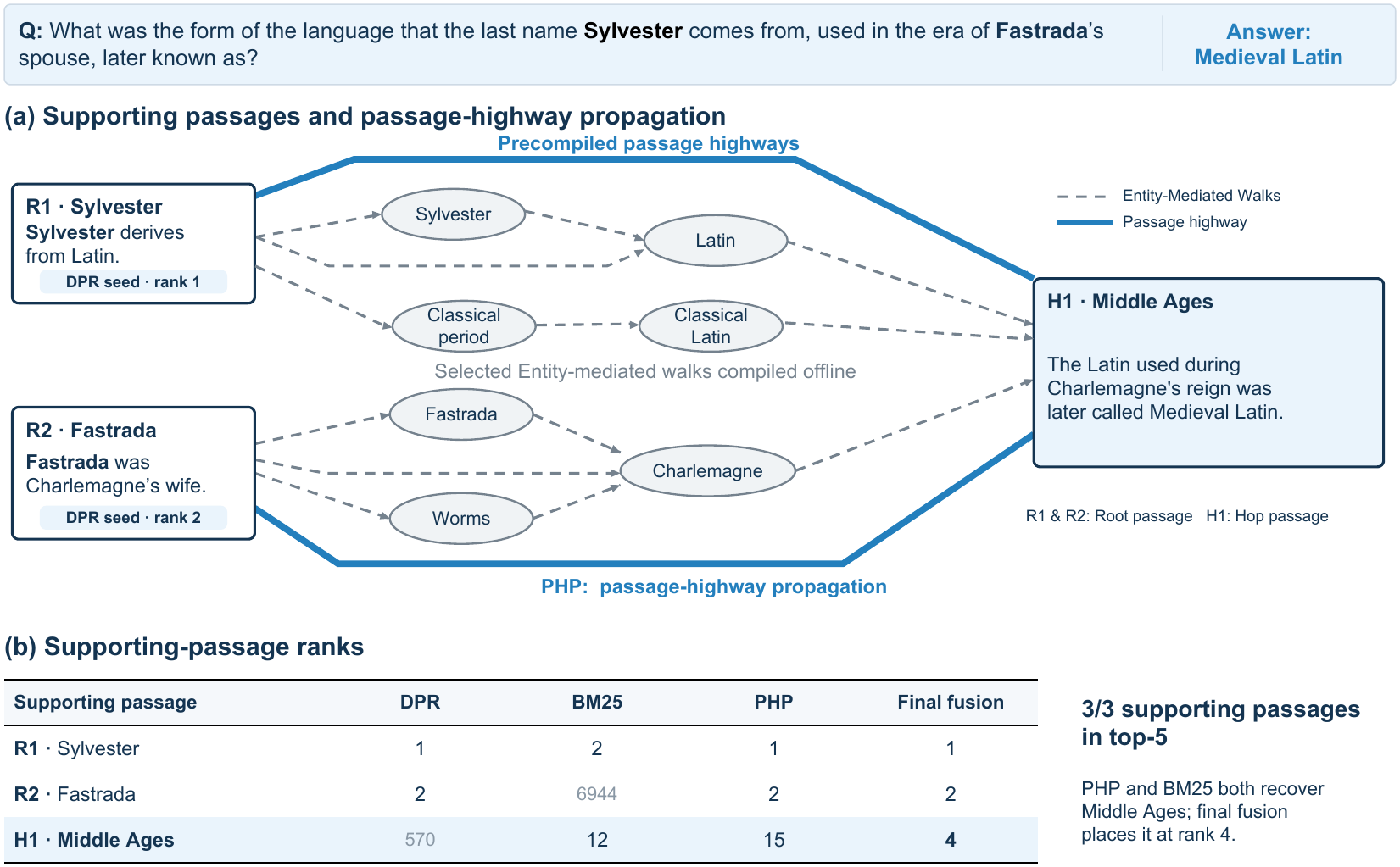}
\caption{PG retrieval example.
Compiled passage highways enable PHP to retrieve
hop evidence from DPR passage seeds; fusion with
DPR and BM25 places all three supporting passages
in the top five.
Ranks are 1-based.}
  \label{Fig: Case1}
\end{figure*}

\begin{figure*}[htbp]
  \centering
  \includegraphics[width=0.95\textwidth, height=6.5cm, keepaspectratio]{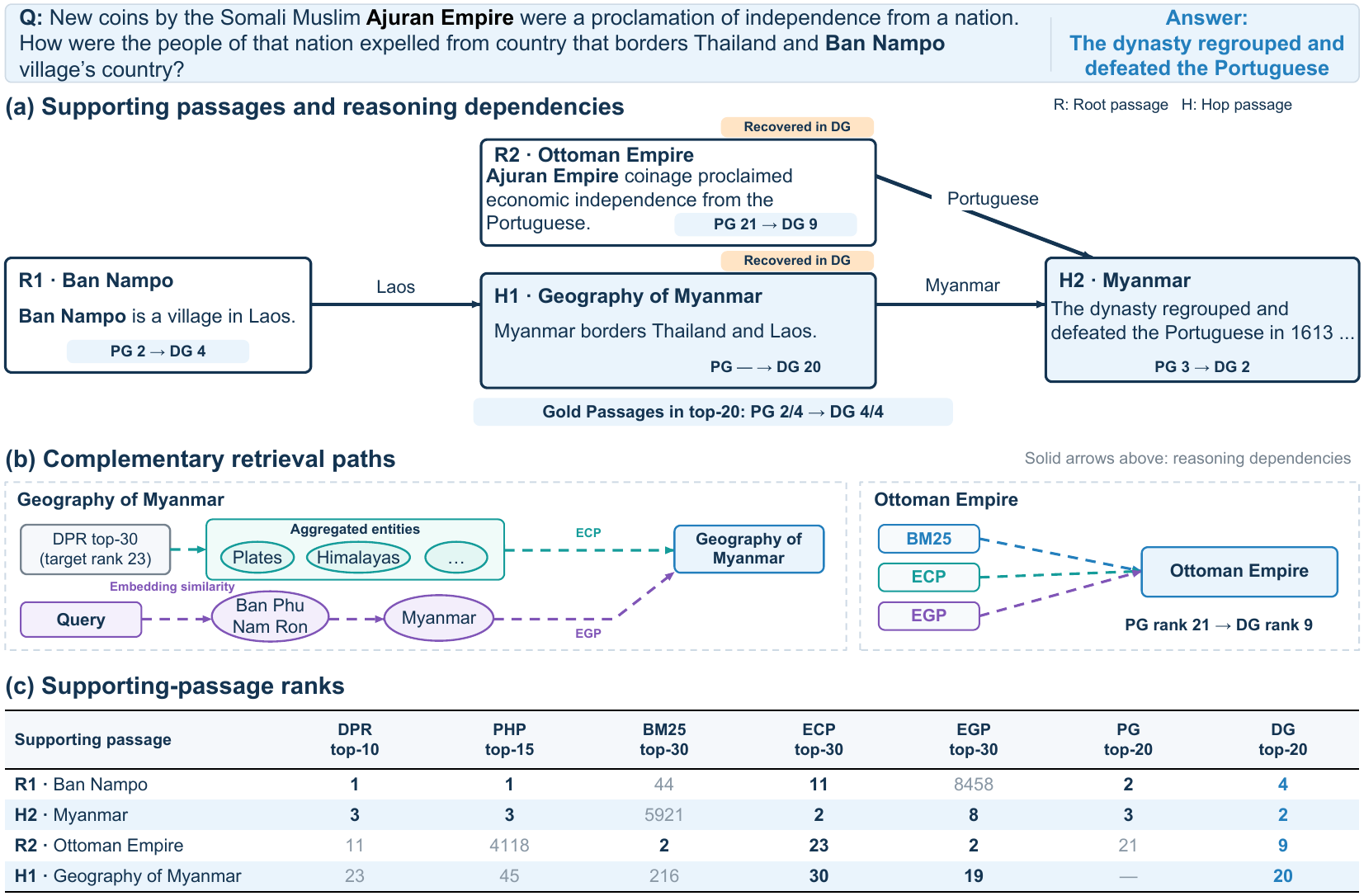}
\caption{Complementary evidence retrieval with DG:
(a) supporting passages and reasoning dependencies;
(b) entity-level retrieval paths;
(c) supporting-passage ranks.
All ranks are 1-based. Bold values fall within the
corresponding retrieval budget; ``---'' denotes absence
from the PG candidate pool.}
\label{fig:case-dg}
\end{figure*}

\section{Case Study}
\label{app:cases}
\subsection{Passage-Graph Retrieval}
\label{app:pg-case}

\Cref{Fig: Case1} illustrates how compiled passage connections
support hop-evidence retrieval.
In the indexed graph, the root passages
\textit{Sylvester} and \textit{Fastrada} connect to
\textit{Middle Ages} through entities such as
\textit{Latin} and \textit{Charlemagne}.
Offline compilation aggregates these walks into
weighted passage highways.

For this query, DPR ranks the two root passages
first and second but places \textit{Middle Ages}
at rank 570.
Starting from these passage seeds, PHP retrieves it
at rank 15 through the compiled highways without
online entity traversal.
BM25 also retrieves it at rank 12.
Source-count fusion then places it fourth, bringing
all three supporting passages into the top five.

\subsection{Complementary Entity-Level Retrieval}
\label{app:dg-case}

Figure~\ref{fig:case-dg} illustrates how entity-level paths
complement PG. PG retrieves two of the four supporting
passages in its top 20. \emph{Geography of Myanmar} ranks 23rd in the DPR top-30 pool.
ECP retrieves it using aggregated entity scores,
including contributions from its own extracted entities. EGP provides another source through
the embedding-matched entity \emph{Ban Phu Nam Ron},
its connection to \emph{Myanmar}, and passage projection.
The two entity paths jointly place the passage at rank 20
after fusion. Together with BM25, they place \emph{Ottoman Empire}
at rank 9 in DG, up from rank 21 in PG, bringing all four
supporting passages into DG's top 20.

\clearpage
\end{document}